\documentclass[letterpaper,10pt,journal,twoside]{IEEEtran}
\usepackage[T1]{fontenc}
\usepackage{amsmath,amssymb}
\usepackage{graphicx}
\usepackage{booktabs,array,multirow}
\usepackage{algorithm}
\usepackage{algpseudocode}
\usepackage{cite}
\usepackage{microtype}
\usepackage{flushend}
\usepackage[hidelinks]{hyperref}
\newcommand{\SimulationRows}{%
Active Disambiguation & 0.7 (1/144) & 5.87 & 2.1 (1/48) & 5.52 \\
AmbResVLM & 0.0 (0/144) & 1.00 & 0.0 (0/48) & 1.00 \\
PROGrasp & 51.4 (74/144) & 1.88 & 31.3 (15/48) & 1.77 \\
\midrule
\textbf{FAD (Ours)} & \textbf{97.9} (141/144) & 1.96 & \textbf{93.8} (45/48) & 2.38 \\
\quad w/o Cumulative Evidence & 31.3 (45/144) & 4.63 & 0.0 (0/48) & 6.00 \\
\quad w/o Feedback Planning & 1.4 (2/144) & 5.82 & 43.8 (21/48) & 4.25 \\
}
\newcommand{\RealRows}{%
Active Disambiguation & 0.0 (0/24) & 0.0 & 5.46 & 7.79 & 23/24 \\
AmbResVLM & 0.0 (0/24) & 0.0 & 1.00 & 3.00 & 0/24 \\
PROGrasp & 0.0 (0/24) & 0.0 & 1.25 & 5.04 & 2/24 \\
\midrule
\textbf{FAD (Ours)} & \textbf{62.5} (15/24) & \textbf{100.0} & 2.33 & 3.33 & 0/24 \\
\quad w/o Cumulative Evidence & 0.0 (0/24) & 0.0 & 6.00 & 7.00 & 24/24 \\
\quad w/o Feedback Planning & 29.2 (7/24) & 46.7 & 3.71 & 4.71 & 10/24 \\
}

\newcommand{\fad}{FAD}
\newcommand{\C}{\mathcal{C}}
\newcommand{\A}{\mathcal{A}}
\newcommand{\E}{\mathcal{E}}
\newcommand{\U}{\mathcal{U}}
\newcommand{\V}{\mathcal{V}}
\newtheorem{proposition}{Proposition}

\title{Feedback-Aware Task Grounding for Embodied Robots under Incomplete Human Guidance}

\author{Yiwei~Liu, Luwei~Yang, and Dongliang~Zheng%
\thanks{This work was supported in part by the National Natural Science Foundation of China under Grant 62603467 and in part by the Shenzhen Science and Technology Program under Grant JCYJ20260611155951062. \textit{(Corresponding author: Luwei Yang.)}}%
\thanks{Yiwei Liu is with the School of Science and Engineering, The Chinese University of Hong Kong, Shenzhen, Guangdong 518172, China, and the Shenzhen Research Institute of Big Data, Shenzhen 518172, China (e-mail: yiweiliu1@link.cuhk.edu.cn).}%
\thanks{Luwei Yang is with the Shenzhen Research Institute of Big Data, Shenzhen 518172, China (e-mail: yangluwei@sribd.cn).}%
\thanks{Dongliang Zheng is with the Shanghai Research Institute for Intelligent Autonomous Systems, Shanghai Institute of Intelligent Science and Technology, State Key Laboratory of Autonomous Intelligent Unmanned Systems, and Frontiers Science Center for Intelligent Autonomous Systems of Ministry of Education, Tongji University, Shanghai 201203, China (e-mail: dzheng46@tongji.edu.cn).}%
}

\hypersetup{
  pdftitle={Feedback-Aware Task Grounding for Embodied Robots under Incomplete Human Guidance},
  pdfauthor={Yiwei Liu; Luwei Yang; Dongliang Zheng}
}

\begin{document}
\maketitle
\thispagestyle{empty}
\pagestyle{empty}

\begin{abstract}
Interactive disambiguation enables assistive robots to resolve ambiguous user instructions by querying the human before acting. Existing policies, however, rely on an \emph{ideal-answerer assumption}: any attribute separating visual candidates can be resolved by the user on demand. Under truthful yet partial feedback (e.g., ``green or yellow; I cannot tell which''), visual discriminability no longer implies human answerability, causing standard policies to repeat unanswerable queries, discard earlier constraints, or halt unresolved. We present \emph{Feedback-Aware Disambiguation (\fad)}, combining (i) cumulative set-valued evidence filtering that monotonically intersects disjunctive constraints across turns and (ii) feedback-induced equivalence partitioning that merges unresolved attribute values and selects questions maximizing expected candidate reduction. Across 192 MuJoCo tabletop layouts (1,152 paired episodes), \fad{} achieves 97.9\% (141/144) task success on four-object scenes and 93.8\% (45/48) on five-object scenes in 1.96 and 2.38 mean questions---beating PROGrasp by 46.5 and 62.5 percentage points with zero repeated-attribute queries. On a physical PiPER arm with an eye-in-hand RGB-D camera across 24 autonomously rearranged six-object closed-loop trials (144 paired episodes, 139 transfers, zero collisions), \fad{} achieves 62.5\% (15/24) overall task success in 2.33 questions and 3.33 VLM calls---reaching 100.0\% (15/15) under faithful zero-shot perception and 100.0\% (24/24) verified physical delivery---whereas Active Disambiguation, AmbResVLM, PROGrasp, and \fad{} without cumulative evidence all score 0.0\% (0/24).
\end{abstract}

\begin{IEEEkeywords}
Natural Dialog for HRI, Cognitive Human-Robot Interaction, Intention Recognition, Semantic Scene Understanding.
\end{IEEEkeywords}

\section{Introduction}
\label{sec:intro}
\IEEEPARstart{E}{mbodied} assistants must translate underspecified human instructions into concrete physical target decisions. Advances in language-conditioned planning and multimodal robot policies have substantially broadened the instructions robots can interpret and execute~\cite{ichter2023saycan,driess2023palme,zitkovich2023rt2}. In everyday workspaces, however, human requests are frequently ambiguous, and follow-up clarifications are often incomplete: a user may remember only a coarse color range, a general geometry, or an approximate region of the workspace. Reliable interactive grounding therefore requires not only asking clarifying questions, but also reasoning productively when human replies resolve only part of the queried ambiguity.

Prior interactive disambiguation methods implicitly rely on an \emph{ideal-answerer assumption}: if two objects are visually distinguishable along some attribute, asking the user about that attribute will separate them. Both candidate-confirmation protocols~\cite{shridhar2018interactive,shridhar2020ingress} and open-ended vision--language dialogue frameworks~\cite{kang2024prograsp,chisari2025ambres} select questions based on visual uncertainty or candidate separation and expect the response to resolve the queried distinction. When a cooperative user replies truthfully at a coarser granularity---for instance, responding ``green or yellow; I cannot tell which'' to a color question following ``Bring me that object''---this premise breaks down. The reply eliminates red and pink candidates while leaving green and yellow objects unresolved. Asking again for an exact color wastes an interaction turn without yielding new separation, whereas discarding the color constraint on the next turn causes a subsequent shape answer (``a box'') to reintroduce previously excluded boxes. This scenario exposes a fundamental principle of interactive grounding: \emph{visual discriminability does not imply human answerability}.

Ignoring this gap incurs a direct joint cost in task success and human effort. Policies that persist in querying unanswerable distinctions burn through their clarification budget without converging, while policies that terminate after a fixed turn or a single unresolved answer keep dialogue short at the expense of task completion. Evaluating disambiguation policies therefore requires jointly tracking task success rate (TSR) and delivered clarification questions across matched interaction budgets: an effective policy should resolve substantially more tasks within the same number of human turns.

\begin{figure*}[t]
\centering
\includegraphics[width=\textwidth]{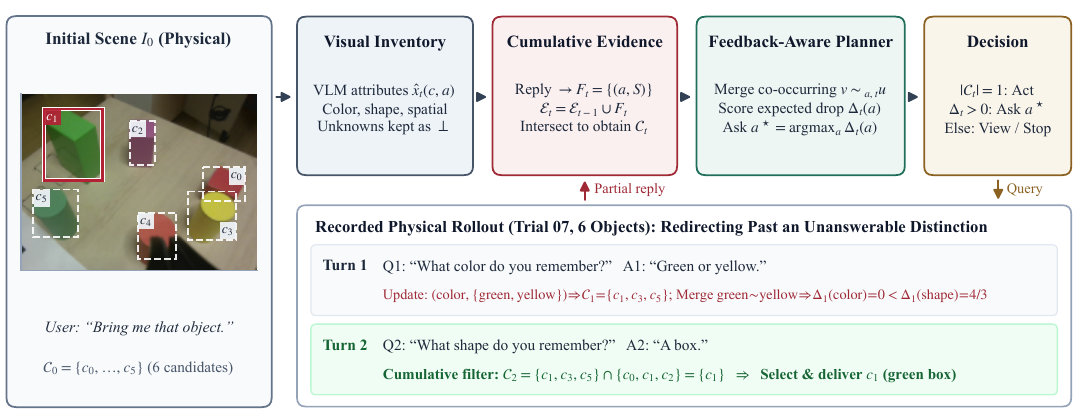}
\caption{Overview of Feedback-Aware Disambiguation (\fad). From an initial wrist-camera observation $I_0$ and ambiguous request, a VLM estimates an object attribute inventory $\hat{x}_t(c,a)$. Each human reply is parsed into set-valued constraints $F_t$ and intersected into the cumulative evidence state $\E_t$. The feedback-aware planner merges co-occurring values via $\sim_{a,t}$ to form response equivalence classes and queries the attribute $a^\star$ maximizing expected candidate reduction $\Delta_t(a)$. In the recorded six-object physical rollout (Trial~07), the partial color answer ``green or yellow'' narrows candidates to $\C_1=\{c_1,c_3,c_5\}$ and merges $\mathrm{green}\sim\mathrm{yellow}$, driving $\Delta_1(\mathrm{color})=0 < \Delta_1(\mathrm{shape})=4/3$ and redirecting Turn~2 to shape, which intersects with $\C_1$ to identify and deliver the green box ($c_1$).}
\label{fig:overview}
\end{figure*}

We introduce \emph{Feedback-Aware Disambiguation (\fad)}, an interactive task-grounding framework designed to sustain multi-turn progress under truthful partial human feedback (Fig.~\ref{fig:overview}). Rather than entrusting multi-turn state tracking and question selection to unconstrained end-to-end prompting, \fad{} separates semantic perception and reply parsing from a deterministic symbolic reasoning state. First, a \emph{cumulative set-valued evidence} module converts each reply into disjunctive attribute constraints and monotonically intersects them across turns while preserving candidates with unobserved attributes. Second, a \emph{feedback-aware question planner} constructs an equivalence relation over attribute values that co-occur in prior partial answers, scores each candidate attribute by its expected residual candidate count over the resulting response classes, and selects the attribute yielding the largest expected candidate elimination. Whenever prior feedback renders an attribute uninformative over the remaining candidates, its expected reduction drops identically to zero, redirecting clarification to a complementary distinction such as shape or spatial grouping without ad-hoc blacklisting.

We evaluate \fad{} against three representative disambiguation baselines---Active Disambiguation~\cite{liu2026active}, AmbResVLM~\cite{chisari2025ambres}, and PROGrasp~\cite{kang2024prograsp}---and two component ablations across 192 MuJoCo tabletop layouts (144 four-object and 48 five-object scenes; 1,152 paired episodes) and 24 autonomously rearranged six-object closed-loop physical manipulation trials on a PiPER arm with an eye-in-hand RGB-D camera (144 paired physical episodes). Across every matched budget from two to six questions, \fad{} surpasses all baselines and ablations on all three benchmarks, achieving 97.9\% and 93.8\% simulation TSR and 62.5\% (15/24) physical-robot TSR---100.0\% (15/15) under faithful zero-shot VLM perception alongside 100.0\% (24/24) verified physical target deliveries---while never issuing a repeated-attribute query.

Our main contributions are threefold:
\begin{enumerate}
\item We formalize the \emph{ideal-answerer assumption} in embodied disambiguation and characterize how truthful partial feedback decouples visual discriminability from human answerability.
\item We propose \fad{}, combining cumulative set-valued evidence filtering with feedback-induced equivalence-class question planning, and prove its soundness under truthful feedback and automatic suppression of exhausted distinctions.
\item We validate \fad{} across 1,152 MuJoCo simulation episodes and an autonomous 24-trial six-object closed-loop physical robot benchmark (144 paired episodes, 139 physical block transfers, 100\% verified target delivery), together with perception-versus-dialogue attribution and inference-cost diagnostics.
\end{enumerate}

\section{Related Work}
\label{sec:related}
\subsection{Interactive Visual Grounding and Active Disambiguation}
Interactive grounding resolves ambiguous referring expressions by soliciting targeted human input before manipulation. Early frameworks combined referring-expression comprehension with yes/no candidate confirmations or object-centric verification queries~\cite{shridhar2018interactive,shridhar2020ingress}. Subsequent attribute-guided and open-world approaches formulated multi-turn questioning over object attributes, spatial relations, or scene descriptions to narrow candidate hypotheses~\cite{yang2022attribute,mo2023seeask}. More recently, vision--language models (VLMs) have enabled free-form clarification dialogues, pragmatic candidate scoring, and joint active perception--questioning policies~\cite{kang2024prograsp,chisari2025ambres,liu2026active}.

Across confirmation-based, attribute-based, and free-form interfaces, question selection and post-reply grounding are commonly designed around an ideal-answerer channel: questions are chosen to separate visually distinct candidates, and user answers are expected to provide that separation cleanly. Expressive natural-language generation does not overcome a user's coarse memory or inability to distinguish fine attributes; when the human returns a truthful disjunction such as ``red or pink'' or ``one of the objects on the left,'' multi-turn loops that fail to couple cumulative set constraints with observed answer granularity either stall on repeated distinctions or overwrite earlier progress. \fad{} directly addresses this failure mode by maintaining an explicit set-valued constraint state and adapting question utility to the equivalence classes revealed by prior answers.

\subsection{Uncertainty-Aware Clarification and Embodied Foundation Models}
Deciding when and what to ask has long been studied in active robot learning, help-seeking, and POMDP-based interactive grounding~\cite{cakmak2012questions,tellex2014help,shridhar2020ingress,zhang2021invigorate}. Recent uncertainty-alignment frameworks calibrate LLM planners to request human assistance when prediction entropy or conformal sets indicate task ambiguity~\cite{ren2023knowno,park2024clara}. While these methods identify \emph{when} clarification is warranted, sustaining effective multi-turn disambiguation under partial guidance requires modeling \emph{which distinctions are actually answerable} by the respondent so that limited human turns are not spent on uninformative follow-ups.

Meanwhile, visual--language foundation models~\cite{radford2021clip,alayrac2022flamingo,li2023blip2,liu2023llava}, cross-embodiment robot policies~\cite{brohan2022rt1,openx2024rtx,kim2024openvla,octo2024generalist}, and language-driven robotic planners~\cite{huang2023inner,liang2023code,huang2023voxposer} have rapidly advanced perception, semantic reasoning, and executable skill generation. \fad{} is complementary to these advances: it utilizes an off-the-shelf VLM strictly as a zero-shot perception and reply-parsing frontend while delegating multi-turn evidence accumulation and feedback-aware question planning to a transparent, deterministic decision layer.

\section{Problem Formulation}
\label{sec:problem}
Consider an embodied tabletop scene with an initial shared RGB observation $I_0$ containing $N$ registered candidate objects $\C_0 = \{c_1, \ldots, c_N\}$ with persistent identities. A human user intends a fixed target object $g^\star \in \C_0$ and issues an ambiguous initial instruction $u_0$ compatible with multiple candidates. At interaction turn $t \ge 0$, the robot holds visual observations $I_{0:t}$ and dialogue history $H_t = \{(q_\tau, r_\tau)\}_{\tau=1}^{t}$. At each decision step, the policy chooses among asking a clarification question $q_{t+1}$, acquiring an additional viewpoint from a finite bank of available camera observations, committing to a candidate $s \in \C_0$, or terminating unresolved ($s = \varnothing$).

Each candidate object possesses semantic and spatial attributes $a \in \A$ taking values in finite attribute domains $\V_a$. Under \emph{truthful partial feedback}, a human reply $r_t$ to question $q_t$ communicates one or more set-valued constraints of the form $(a, S)$, where $S \subseteq \V_a$ is a nonempty set of admissible values containing the target's true attribute value $x^\star(g^\star, a) \in S$. For example, the response ``green or yellow; I cannot tell which'' induces $(\mathrm{color}, \{\mathrm{green}, \mathrm{yellow}\})$. Because the user's underlying recollection of each attribute is fixed over an episode, repeating or rephrasing a query about the same unresolved distinction does not sharpen $S$, whereas querying complementary attributes can jointly identify $g^\star$.

The robot operates under a finite clarification budget $B$ counting every question delivered after $u_0$. Across $M$ episodes with targets $\{g_i^\star\}_{i=1}^M$, final selections $\{s_i\}_{i=1}^M$, and delivered question counts $\{Q_i\}_{i=1}^M$, we evaluate overall task success rate (TSR) and mean clarification count $\overline{Q}$ across all episodes:
\begin{align}
 \mathrm{TSR} &= \frac{1}{M}\sum_{i=1}^{M}\mathbf{1}[s_i = g_i^\star], \label{eq:tsr}\\
 \overline{Q} &= \frac{1}{M}\sum_{i=1}^{M} Q_i. \label{eq:q}
\end{align}
To compare disambiguation efficiency at identical interaction allowances independently of early stopping or prolonged questioning, we evaluate the budget-conditioned task success curve for $b \in \{0, 1, \ldots, B\}$:
\begin{equation}
 \mathrm{TSR}(b) = \frac{1}{M}\sum_{i=1}^{M}\mathbf{1}\bigl[s_i = g_i^\star \ \land\ Q_i \le b\bigr].
 \label{eq:budget}
\end{equation}

\section{Feedback-Aware Disambiguation}
\label{sec:method}
\fad{} structures interactive grounding into three coupled modules (Fig.~\ref{fig:overview}, Algorithm~\ref{alg:fad}): zero-shot VLM attribute perception and reply parsing, cumulative set-valued candidate filtering, and feedback-aware question planning over response-induced equivalence classes.

\subsection{Visual Attribute Inventory and Set-Valued Reply Parsing}
Given the current RGB observation $I_t$ and registered candidate bounding boxes, a VLM visual inventory module estimates an attribute map $\hat{x}_t: \C_0 \times \A \to \V_a \cup \{\bot\}$, where $\bot$ denotes an occluded or uncertain attribute value. In parallel, after receiving a human reply $r_t$ to question $q_t$, a lightweight VLM reply parser maps $(q_t, r_t)$ to a set of explicit attribute constraints $F_t = \{(a, S)\}$.

Separating visual hypotheses from user-stated constraints prevents premature commitment. Whereas $\hat{x}_t(c, a)$ reflects the robot's visual estimate of object $c$, each atom $(a, S) \in F_t$ faithfully retains all disjunctive alternatives stated by the user (e.g., $S = \{\mathrm{green}, \mathrm{yellow}\}$) without collapsing them to a single visually salient value. Unmentioned attributes contribute no constraint to $F_t$.

\subsection{Cumulative Set-Valued Candidate Filtering}
\fad{} maintains a cumulative evidence store $\E_t$ updated monotonically across turns:
\begin{equation}
 \E_0 = \emptyset, \qquad \E_t = \E_{t-1} \cup F_t.
 \label{eq:evidence}
\end{equation}
The active candidate set $\C_t$ comprises all objects whose estimated attributes remain compatible with every accumulated constraint:
\begin{equation}
\begin{split}
 \C_t = \bigl\{c \in \C_0 :\ &\forall (a, S) \in \E_t,\\
 &\hat{x}_t(c, a) \in S \ \lor\ \hat{x}_t(c, a) = \bot\bigr\}.
\end{split}
 \label{eq:candidates}
\end{equation}
Within each constraint $(a, S)$, admissible values act disjunctively; across constraints and turns, evidence acts conjunctively. Retaining candidates with $\hat{x}_t(c, a) = \bot$ avoids falsely eliminating partially occluded objects before a clearer view is acquired. Whenever a new viewpoint refreshes $\hat{x}_t$, \fad{} recomputes $\C_t$ against the complete accumulated store $\E_t$. The policy commits to the unique object whenever $|\C_t| = 1$ and terminates unresolved if $|\C_t| = 0$.

\subsection{Feedback-Induced Equivalence Partitioning and Planning}
\label{sec:planning}
Standard attribute-based planners score a candidate query on attribute $a$ by how finely the raw visual values $\{\hat{x}_t(c, a) : c \in \C_t\}$ partition $\C_t$. Under partial human feedback, however, raw visual partitions systematically overestimate the value of querying attributes whose fine distinctions the user cannot supply.

To align question utility with observed human answerability, \fad{} induces a \emph{feedback equivalence relation} $\sim_{a,t}$ over $\V_a$ from the accumulated constraints $\E_t$. Specifically, $\sim_{a,t}$ is defined as the reflexive, symmetric, and transitive closure of co-occurrence within observed constraint sets:
\begin{equation}
 v \sim_{a,t} v' \quad \text{whenever } \exists\, (a, S) \in \E_t \text{ with } \{v, v'\} \subseteq S.
 \label{eq:equiv}
\end{equation}
Prior to receiving feedback on attribute $a$, $\sim_{a,t}$ is the identity relation, so distinct visual values form distinct classes. Once the user answers ``green or yellow,'' the values $\mathrm{green}$ and $\mathrm{yellow}$ merge into a single equivalence class $[\mathrm{green}]_{\sim_{a,t}} = \{\mathrm{green}, \mathrm{yellow}\}$.

Partitioning the known remaining candidates $\C_t \setminus \U_{a,t}$ (where $\U_{a,t} = \{c \in \C_t : \hat{x}_t(c, a) = \bot\}$ has size $u = |\U_{a,t}|$) according to the quotient classes of $\sim_{a,t}$ yields $K_{a,t}$ nonempty response classes $\{P_{a,t,j}\}_{j=1}^{K_{a,t}}$ with cardinalities $n_j = |P_{a,t,j}|$ and $\sum_{j=1}^{K_{a,t}} n_j = n - u$, where $n = |\C_t|$. Under a uniform prior over known remaining candidates, receiving a reply identifying class $P_{a,t,j}$ occurs with probability $n_j / (n - u)$ and leaves $u + n_j$ compatible candidates (since unknown-attribute objects remain compatible with every class). The expected residual candidate count $\widehat{R}_t(a)$ and expected candidate reduction $\Delta_t(a)$ are therefore
\begin{equation}
 \widehat{R}_t(a) = u + \frac{\sum_{j=1}^{K_{a,t}} n_j^2}{\sum_{j=1}^{K_{a,t}} n_j},
 \qquad
 \Delta_t(a) = n - \widehat{R}_t(a).
 \label{eq:utility}
\end{equation}
Attributes with $K_{a,t} < 2$ cannot separate known candidates and are excluded. Among attributes with $\Delta_t(a) > 0$, \fad{} queries $a^\star = \arg\max_{a \in \A} \Delta_t(a)$ using a deterministic tie-breaking order. If no positive-gain question remains while some attribute is unknown ($\exists\, c \in \C_t, a \in \A : \hat{x}_t(c,a) = \bot$) and an unseen viewpoint is available, \fad{} acquires a new observation to refresh $\hat{x}_t$; otherwise, it terminates unresolved.

\begin{proposition}[Soundness and Non-Redundancy]
\label{prop:fad}
Let the human respondent provide truthful partial feedback ($x^\star(g^\star, a) \in S$ for all $(a, S) \in F_t$) and let the visual inventory be faithful ($\hat{x}_t(g^\star, a) \in \{x^\star(g^\star, a), \bot\}$). Then:
\begin{enumerate}
\item \emph{Monotonic soundness:} Under a fixed visual inventory, $g^\star \in \C_t \subseteq \C_{t-1}$ for all $t \ge 1$.
\item \emph{Automatic suppression of exhausted distinctions:} For any attribute $a$ with $n - u > 0$, $\Delta_t(a) \ge 0$, with $\Delta_t(a) = 0$ if and only if $K_{a,t} = 1$.
\end{enumerate}
\end{proposition}
\begin{IEEEproof}
For (1), $\E_{t-1} \subseteq \E_t$ immediately implies $\C_t \subseteq \C_{t-1}$ by~\eqref{eq:candidates}. For every $(a, S) \in \E_t$, truthfulness and visual faithfulness give either $\hat{x}_t(g^\star, a) = x^\star(g^\star, a) \in S$ or $\hat{x}_t(g^\star, a) = \bot$, so $g^\star \in \C_t$. For (2), substituting $n - u = \sum_{j=1}^{K_{a,t}} n_j$ into~\eqref{eq:utility} yields
\begin{align*}
 \Delta_t(a) &= (n - u) - \frac{\sum_j n_j^2}{\sum_j n_j} \\
             &= \frac{\bigl(\sum_j n_j\bigr)^2 - \sum_j n_j^2}{\sum_j n_j}
              = \frac{\sum_{j \neq k} n_j n_k}{\sum_j n_j} \ge 0.
\end{align*}
Since $n_j \ge 1$ for every nonempty class, $\sum_{j \neq k} n_j n_k = 0$ if and only if $K_{a,t} = 1$.
\end{IEEEproof}

Proposition~\ref{prop:fad} highlights two practical consequences. First, once a partial color answer merges all surviving candidates' colors into a single equivalence class (e.g., $\mathrm{green} \sim \mathrm{yellow}$ over $\{c_1, c_3, c_5\}$ in Fig.~\ref{fig:overview}), $\Delta_t(\mathrm{color})$ vanishes identically, steering \fad{} to a complementary attribute such as shape ($\Delta_t(\mathrm{shape}) = 4/3$). Second, unlike heuristic attribute blacklists, \fad{} suppresses an attribute only to the extent that its distinctions are exhausted over $\C_t$: if an unmerged value remained among $\C_t$, $K_{a,t} \ge 2$ would still yield $\Delta_t(a) > 0$.

\begin{algorithm}[t]
\caption{Feedback-Aware Disambiguation (\fad)}
\label{alg:fad}
\begin{algorithmic}[1]
\Require Initial RGB $I_0$, registered candidates $\C_0$, question budget $B$, step limit $T_{\max}$
 \State Compute $\hat{x}_0$ from $I_0$; initialize $\E_0 \gets \emptyset$, $q \gets 0$
\For{$t = 0, \ldots, T_{\max}-1$}
 \State Compute $\C_t$ from $\hat{x}_t$ and $\E_t$ via~\eqref{eq:candidates}
 \If{$|\C_t| = 1$} \State \Return unique candidate $c \in \C_t$ \EndIf
 \If{$|\C_t| = 0$} \State \Return unresolved ($\varnothing$) \EndIf
 \State Form classes $\{P_{a,t,j}\}$ via~\eqref{eq:equiv} and $\Delta_t(a)$ via~\eqref{eq:utility}
 \If{$\max_{a \in \A} \Delta_t(a) > 0$}
  \If{$q = B$} \State \Return unresolved ($\varnothing$) \EndIf
  \State $a^\star \gets \arg\max_{a \in \A} \Delta_t(a)$ \Comment{deterministic tie order}
  \State Ask $q_{t+1}$ for attribute $a^\star$; $q \gets q + 1$
  \State Parse $r_{t+1}\!\to\!F_{t+1}$; $\E_{t+1} \gets \E_t \cup F_{t+1}$; $\hat{x}_{t+1} \gets \hat{x}_t$
 \ElsIf{missing attributes in $\C_t$ and view available}
  \State Capture $I_{t+1}$, refresh $\hat{x}_{t+1}$; $\E_{t+1} \gets \E_t$
 \Else
  \State \Return unresolved ($\varnothing$)
 \EndIf
\EndFor
\State \Return unresolved ($\varnothing$)
\end{algorithmic}
\end{algorithm}

\section{Experimental Setup}
\label{sec:protocol}
We evaluate interactive target grounding across controlled MuJoCo simulation benchmarks and an autonomous six-object closed-loop physical robot benchmark. Every grounding episode starts from an ambiguous command and ends when the policy commits to a registered candidate object or terminates unresolved, measuring target grounding accuracy and human clarification effort prior to physical manipulation.

\subsection{Simulation Benchmark and Partial-Feedback Protocol}
Simulation experiments use a PiPER 6-DoF robotic arm in MuJoCo~\cite{todorov2012mujoco} equipped with an eye-in-hand RGB pinhole camera ($960 \times 720$ pixels, $60^\circ$ vertical field of view). We construct 192 distinct tabletop layouts spanning two complexity tiers: 144 \emph{four-object} layouts containing red, green, and pink boxes plus a yellow cylinder, and 48 \emph{five-object} layouts containing red and green boxes, red and green cylinders, and a pink box. The five-object tier introduces repeated colors across shapes so that multiple complementary attributes are frequently needed to isolate the target. Object poses and camera viewpoints vary across layouts, and each layout provides an initial shared view together with two additional robot-camera views in a shared observation bank.

In every episode, the initial command is ``Bring me that object.'' Policies observe only the RGB images, registered candidate bounding boxes with persistent identifiers, and viewpoint descriptions. For paired cross-method evaluation, all six configurations are evaluated on the exact same layouts, preset target objects, and deterministic cooperative partial-feedback user model. Each queried attribute elicits a fixed truthful partial recollection of the target:
\begin{itemize}
\item \emph{Color:} coarse disjunction $\{\mathrm{red}, \mathrm{pink}\}$ or $\{\mathrm{green}, \mathrm{yellow}\}$;
\item \emph{Shape:} broad geometry class (\emph{box} or \emph{cylinder});
\item \emph{Horizontal / Vertical group:} half-space partition by ordered candidate centers in the initial shared view, placing $\lceil N/2 \rceil$ candidates in the left (or upper) group.
\end{itemize}
Targets are sampled from objects uniquely identifiable by the conjunction of their remembered attributes. A shared lexical router maps any free-form or structured policy question to one supported attribute following the fixed priority order: vertical cues, horizontal cues, explicit shape requests, color cues, remaining shape terms, and object name/identifier requests (unmatched queries default to color; name/ID queries report that the label is not remembered; compound queries return one attribute). Because the remembered profile stays fixed throughout an episode, repeated or rephrased queries on the same attribute return the same coarse granularity.

\subsection{Baselines, Ablations, and Implementation Details}
We compare six configurations across $192 \times 6 = 1{,}152$ paired simulation episodes and $24 \times 6 = 144$ paired physical-robot episodes:
\begin{itemize}
\item \emph{Active Disambiguation}~\cite{liu2026active}: an interactive VLM policy choosing among active viewpoint acquisition, free-form clarification questions, and target selection conditioned on accumulated dialogue.
\item \emph{AmbResVLM}~\cite{chisari2025ambres}: a VLM ambiguity-resolution pipeline that grounds the initial instruction, detects ambiguity, asks a clarifying question, and re-grounds the target after the reply.
\item \emph{PROGrasp}~\cite{kang2024prograsp}: pragmatic human--robot disambiguation combining candidate-conditioned answer compatibility (exponent $0.9$) and dialogue-conditioned visual grounding (exponent $0.1$) over candidate regions, selecting after two clarification rounds.
\item \emph{\fad{} (Ours)}: full framework (Algorithm~\ref{alg:fad}) querying over $\A = \{\mathrm{color}, \mathrm{shape}, \mathrm{horizontal\_group}, \mathrm{vertical\_group}\}$ with that tie-breaking order.
\item \emph{\fad{} w/o Cumulative Evidence}: retains feedback-aware question planning but filters candidates using only the latest turn's constraints $F_t$ instead of $\E_t$.
\item \emph{\fad{} w/o Feedback Planning}: retains cumulative evidence $\E_t$ but computes $\Delta_t(a)$ over raw visual attribute values without feedback-induced equivalence merging~\eqref{eq:equiv}.
\end{itemize}

All learned perception, grounding, and language modules use the same frozen off-the-shelf VLM (\texttt{qwen3.8-flash}, thinking disabled, temperature $0$, top-$p$ $1$, 2,400-token output cap) without task-specific fine-tuning. Every method shares identical resource limits: a maximum clarification budget of $B = 6$ questions, up to two additional views, and at most $T_{\max} = 10$ decision steps. Unresolved terminations, invalid formatted outputs, and incorrect target selections are counted as task failures in~\eqref{eq:tsr} and~\eqref{eq:budget}.

\begin{table}[t]
\centering
\caption{Simulation Performance Under Partial Human Feedback ($B = 6$). Entries Report TSR (\%) With Exact Counts and Mean Clarification Questions $\overline{Q}$ Across All Episodes.}
\label{tab:simulation}
\footnotesize
\setlength{\tabcolsep}{1.8pt}
\begin{tabular}{@{}lcccc@{}}
\toprule
 & \multicolumn{2}{c}{Four objects ($n=144$)} & \multicolumn{2}{c}{Five objects ($n=48$)} \\
\cmidrule(lr){2-3}\cmidrule(lr){4-5}
Method & TSR (\%) & $\overline{Q}$ & TSR (\%) & $\overline{Q}$ \\
\midrule
\SimulationRows
\bottomrule
\end{tabular}
\end{table}

\begin{figure*}[t]
\centering
\includegraphics[width=\textwidth]{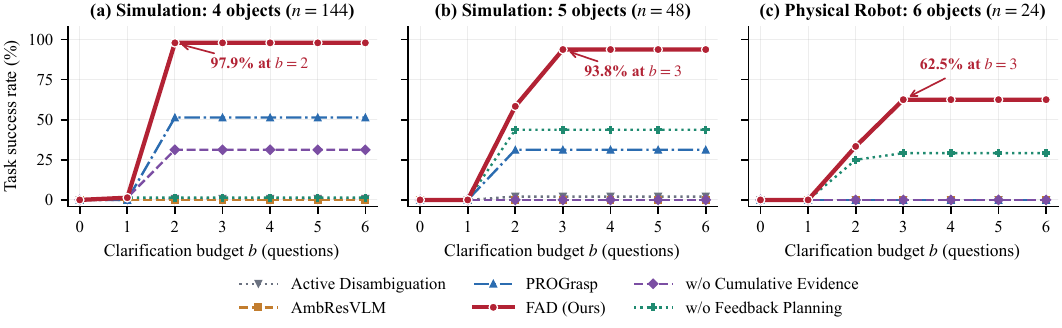}
\caption{Budget-conditioned task success $\mathrm{TSR}(b)$ under truthful partial feedback across (a) four-object MuJoCo layouts, (b) five-object MuJoCo layouts, and (c) autonomously rearranged six-object closed-loop physical PiPER trials. Every clarification question after the initial command is counted. \fad{} outperforms all three external baselines and both component ablations at every budget from $b=2$ through $b=6$ across all three benchmarks.}
\label{fig:curves}
\end{figure*}

\section{Simulation Results}
\label{sec:simulation}
\subsection{Task Grounding Across Matched Clarification Budgets}
Table~\ref{tab:simulation} summarizes overall performance across all 192 MuJoCo layouts. \fad{} resolves 97.9\% (141/144) of four-object tasks and 93.8\% (45/48) of five-object tasks with 1.96 and 2.38 mean questions, respectively. PROGrasp, the strongest external baseline, reaches 51.4\% (74/144) on four-object scenes and drops to 31.3\% (15/48) on five-object scenes---trailing \fad{} by 46.5 and 62.5 percentage points. Active Disambiguation solves only one layout in each tier (0.7\% and 2.1\%), and AmbResVLM solves none (0.0\%).

The budget-conditioned curves in Fig.~\ref{fig:curves}(a)--(b) confirm that \fad{}'s advantage holds at every matched interaction budget from $b = 2$ onward. On four-object scenes, \fad{} reaches its peak 97.9\% TSR within just two questions. On five-object scenes, where repeated colors frequently require combining color, shape, and spatial constraints, \fad{} resolves 58.3\% (28/48) of tasks within two questions and reaches 93.8\% (45/48) by the third question, strictly dominating all baselines and ablations across $b \in \{2,\ldots,6\}$.

Comparing mean question counts with termination outcomes exposes three distinct baseline failure modes under partial feedback:
\begin{itemize}
\item \emph{Budget exhaustion (Active Disambiguation):} It issues 5.87 and 5.52 mean questions (plus 58 and 37 extra-view requests), yet 139/144 and 44/48 episodes terminate unresolved because repeated or object-specific queries fail to adapt to coarse replies.
\item \emph{Premature halting (AmbResVLM):} It stops after exactly one clarification turn ($\overline{Q} = 1.00$), leaving multiple candidates compatible in 142/144 and 46/48 episodes without continuing the dialogue.
\item \emph{Forced guessing (PROGrasp):} Selecting after two turns keeps $\overline{Q}$ low (1.88 and 1.77), but unresolved ambiguity yields 43/144 and 17/48 misidentifications alongside 27/144 and 16/48 structured-output failures.
\end{itemize}
By contrast, \fad{} records zero unresolved terminations across all 192 simulation layouts while keeping mean turns near the minimum required by the partial-feedback profile.

\subsection{Component Ablations and Failure-Mode Analysis}
Removing either core mechanism of \fad{} severely degrades both accuracy and interaction efficiency (Table~\ref{tab:simulation}, Fig.~\ref{fig:curves}):

\emph{Effect of cumulative evidence:} Filtering candidates using only the latest constraint $F_t$ lowers TSR from 97.9\% to 31.3\% (45/144) on four-object scenes and collapses TSR to 0.0\% (0/48) on five-object scenes, while inflating $\overline{Q}$ to 4.63 and 6.00. Although feedback-aware planning switches cleanly from color to shape or spatial queries, forgetting the prior color restriction causes the next partial reply (e.g., ``a box'' or ``left half'') to re-admit previously excluded objects, leaving 96/144 and 48/48 episodes unresolved.

\emph{Effect of feedback-aware planning:} Disabling equivalence-class merging drops four-object TSR to 1.4\% (2/144; $\overline{Q} = 5.82$) and five-object TSR to 43.8\% (21/48; $\overline{Q} = 4.25$). The sharp gap between the two tiers directly illuminates the mechanism of~\eqref{eq:equiv}--\eqref{eq:utility}. In four-object scenes, all objects have distinct visual colors; after a reply such as ``red or pink,'' raw visual partitioning still scores color with positive gain ($\Delta = 1.0$) and traps the policy in repeating color questions for all six turns (139/144 unresolved). In five-object scenes, however, green appears on both a box and a cylinder: when the user replies ``green or yellow,'' both surviving candidates share the same visual color, so even raw visual partitioning yields zero color gain and transitions to shape---solving all 20/20 green-target episodes. On the remaining 28 red/pink-target episodes, red and pink stay visually separable and the ablated planner stalls on color in 27/28 cases. Merging observed alternatives eliminates this trap completely.

\emph{Diagnostic and residual failure analysis:} Across all 192 simulation episodes, \fad{} issues \emph{zero} repeated-attribute queries (0/192) and requires zero extra camera views, systematically redirecting from color (Turn 1) to shape (84 four-object, 43 five-object episodes) or spatial groups (55 four-object, 23 five-object episodes). Inspecting all six residual \fad{} misses (3/144 and 3/48; 3.1\% overall) shows that every failure originates in upstream zero-shot VLM visual perception rather than dialogue reasoning: one four-object episode fails before Turn 1 due to a malformed perception inventory omitting a candidate, two four-object episodes mislabel the pink box visually as purple (leaving only the red box after $\{\mathrm{red}, \mathrm{pink}\}$), and all three five-object misses stem from single-attribute VLM color or shape misclassifications.

\section{Physical Robot Evaluation}
\label{sec:real}
\subsection{Hardware Platform and Autonomous Closed-Loop Benchmark}
To validate transfer from simulation to real wrist-camera imagery, ambient tabletop lighting, and end-to-end physical manipulation, we evaluate all six configurations on a PiPER 6-DoF manipulator with an eye-in-hand Gemini336 RGB-D camera ($1280 \times 720$ pixels). The workspace holds six physical blocks combining repeated colors across shapes with dual ambiguous color pairs: red, green, and pink boxes ($c_0, c_1, c_2$) and yellow, red, and green cylinders ($c_3, c_4, c_5$).

\begin{figure*}[t]
\centering
\includegraphics[width=\textwidth]{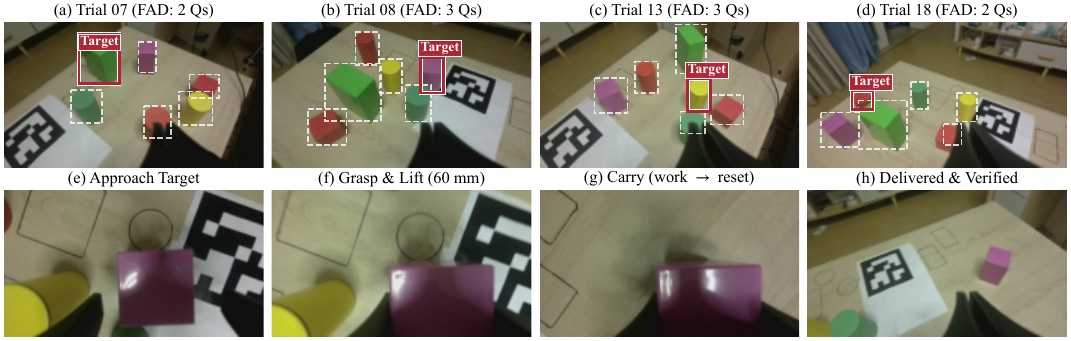}
\caption{Autonomous six-object closed-loop physical evaluation on the PiPER manipulator with a Gemini336 wrist-mounted RGB-D camera. Top row (a)--(d): representative autonomously rearranged six-object layouts with registered candidate boxes (dashed) and target highlights (crimson), annotated with \fad{}'s clarification turns. Bottom row (e)--(h): real-time closed-loop pick-and-deliver execution from Trial~08 (\texttt{object\_2}, pink box, grounded in three questions): pre-grasp approach, 60\,mm grasp and lift, cross-zone carry, and post-delivery verification (\texttt{TRANSFER\_OBSERVED}).}
\label{fig:real}
\end{figure*}

We integrate \fad{} onto a collision-checked MoveIt~2 and FCL autonomous rearrangement harness alternating between \texttt{work} and \texttt{reset} tabletop zones (35\,mm minimum gap, fixed-geometry RGB-D detection). In each closed-loop trial, the robot automatically (i) perceives the randomized six-object layout and captures up to three wrist views, (ii) runs all six frozen methods on the shared observation bank under the Section~\ref{sec:protocol} partial-feedback protocol and \texttt{qwen3.8-flash} VLM, (iii) plans and physically delivers \fad{}'s selected target to the opposite zone with source-clearance and destination verification (\texttt{TRANSFER\_OBSERVED}), and (iv) rearranges the remaining five blocks into randomized poses to start the next trial without human intervention (Fig.~\ref{fig:real}). Across 4 pilot trials and an uninterrupted 20-trial unattended campaign ($n=24$ trials, 144 paired episodes), the robot executes 139 autonomous block transfers with zero collisions and zero human interventions.

\begin{table}[t]
\centering
\caption{Physical-Robot Evaluation on 24 Autonomous Six-Object Closed-Loop Trials ($B = 6$). Entries Report Overall TSR (\%) With Exact Counts, Faithful-Perception TSR ($n=15$), Mean Questions $\overline{Q}$, Mean VLM Calls, and Episodes With Repeated-Attribute Queries (Rep.).}
\label{tab:real}
\footnotesize
\setlength{\tabcolsep}{2.2pt}
\begin{tabular}{@{}lccccc@{}}
\toprule
Method & TSR (\%) & Faith.\ (\%) & $\overline{Q}$ & Calls & Rep. \\
\midrule
\RealRows
\bottomrule
\end{tabular}
\end{table}

\subsection{Grounding Accuracy, Efficiency, and Closed-Loop Execution}
Table~\ref{tab:real} and Fig.~\ref{fig:curves}(c) summarize results across all 24 physical trials. \fad{} resolves 62.5\% (15/24) of layouts overall---65.0\% (13/20) during the continuous 20-trial campaign---in 2.33 mean questions (16 in two questions, 8 in three) and 3.33 VLM calls (4.47\,s mean dialogue time), with zero repeated-attribute queries (0/24), zero extra views, and zero formatting errors. Across matched budgets $b \in \{2,\ldots,6\}$, \fad{} strictly dominates every control, reaching 33.3\% (8/24) at $b=2$ and 62.5\% (15/24) at $b=3$.

By contrast, all three external baselines and \fad{} w/o Cumulative Evidence score 0.0\% (0/24): Active Disambiguation averages 5.46 questions and 7.79 calls (30.8\,s/episode, 35 extra views, 23/24 repeated-attribute episodes, 24/24 unresolved); AmbResVLM halts after 1.00 question (3.00 calls, 24/24 unresolved); PROGrasp fails on 22/24 trials from score-map formatting errors across six real candidates (5.04 calls, $\overline{Q}=1.25$) and misidentifies 2/24; and \fad{} w/o Cumulative Evidence exhausts all 6.00 questions (7.00 calls, 24/24 repeated attributes) as single-turn filtering overwrites prior constraints. Removing equivalence planning (\fad{} w/o Feedback Planning) drops TSR to 29.2\% (7/24; $\overline{Q}=3.71$, 4.71 calls) with 10/24 repeated-attribute stalls, escaping color loops only when surviving objects share one visual color (e.g., red box and red cylinder), matching Section~\ref{sec:simulation}.

Across all 24 trials (139 transfers, zero collisions, zero interventions), \fad{}'s selected object is planned and delivered with 24/24 (100.0\%) verified transfer completion (mean 36.8\,s, range 29.3--54.3\,s, zero task-level fallbacks), yielding 15/24 (62.5\%) end-to-end physical success overall and 13/20 (65.0\%) in the 20-trial campaign.

\subsection{Perception-vs.-Dialogue Attribution and Qualitative Rollouts}
Conditioning on the 15/24 trials where \texttt{qwen3.8-flash} faithfully perceives the target's attributes (shared observations across all methods; Table~\ref{tab:real}, \emph{Faith.}), \fad{} achieves \textbf{100.0\% (15/15)} TSR (13/13 in the continuous 20-trial campaign), confirming Proposition~\ref{prop:fad} on real imagery, whereas \fad{} w/o Feedback Planning solves 7/15 (46.7\%) and all four other controls remain at 0/15 (0.0\%).

Per-object auditing isolates every residual miss. Across the five non-pink blocks, \fad{} achieves 13/14 (92.9\%) TSR (1/1 red box, 3/3 green box, 3/3 yellow cylinder, 5/5 red cylinder, 1/2 green cylinder with one Trial~06 red/green swap). All remaining 8/9 misses occur on the magenta-tinted pink box ($c_2$, 2/10 TSR), labeled \emph{purple} by zero-shot \texttt{qwen3.8-flash} under ambient lighting in 22/24 trials so $\{\mathrm{red},\mathrm{pink}\}$ prunes it before Turn~2. Crucially, unlike simulation where rendered colors occupy canonical lexical centers, physical attributes are continuous whereas symbolic labels are discrete: under real lighting and surface reflectance, $c_2$ sits on a perceptual boundary where either \emph{pink} or \emph{purple} is a plausible description. These 8/9 misses thus reflect intrinsic \emph{physical-world attribute-naming ambiguity} under a hard discrete vocabulary rather than dialogue-planning errors. Across all 24 trials, \fad{} queries color first (24/24), shifts to shape (22/24) or spatial grouping (2/24) on Turn~2, and breaks ties via horizontal (5) or vertical (3) grouping on Turn~3.

Two physical rollouts illustrate end-to-end behavior. In Trial~07 (Fig.~\ref{fig:overview}, Fig.~\ref{fig:real}(a)), ``green or yellow'' narrows candidates to $\C_1=\{c_1,c_3,c_5\}$ and merges $\mathrm{green}\sim\mathrm{yellow}$ ($\Delta_1(\mathrm{color})=0 < \Delta_1(\mathrm{shape})=4/3$); Turn~2 queries shape (``a box''), isolating $c_1$ in two questions (3 calls) before a 43.3\,s verified delivery while all five controls fail (\fad{} w/o Feedback Planning repeats color six times). In Trial~08 (Fig.~\ref{fig:real}(b), (e)--(h)), \fad{} chains color (``red or pink'', $6\!\to\!3$), shape (``box'', $3\!\to\!2$), and horizontal group (``right'', $2\!\to\!1$) in three questions (4 calls) to ground $c_2$ (0/5 controls succeed) and completes a verified 32.4\,s delivery.

\section{Conclusion and Future Work}
\label{sec:conclusion}
We presented Feedback-Aware Disambiguation (\fad{}), an embodied task-grounding framework sustaining multi-turn interaction under truthful partial human guidance. By coupling monotonic set-valued evidence filtering with feedback-induced equivalence partitioning for expected-reduction planning, \fad{} preserves constraints across turns and redirects queries away from unanswerable distinctions. Across 1,152 MuJoCo episodes and 144 physical PiPER episodes spanning 24 autonomous closed-loop six-object trials (139 transfers, 100\% verified delivery), \fad{} outperforms Active Disambiguation, AmbResVLM, PROGrasp, and both ablations at every budget $b \in \{2,\ldots,6\}$ with fewer VLM calls and zero repeated-attribute queries.

Several directions extend this work toward open-ended human--robot collaboration. First, replacing deterministic profiles with live human studies will test robustness to unconstrained phrasing, noisy utterances, and mid-dialogue intent revisions via probabilistic soft constraints. Second, as exposed by our 24-trial audit, coupling calibrated VLM attribute distributions and soft prototype alignment with set-valued filtering will bridge continuous physical appearance and discrete vocabularies (e.g., boundary \emph{pink}/\emph{purple} naming ambiguity) to close the gap between 100\% dialogue soundness and end-to-end grounding. Finally, balancing question cognitive load against robot motion costs will enable richer manipulation in clutter.


\end{document}